\documentclass[conference]{IEEEtran}
\IEEEoverridecommandlockouts
\usepackage{cite}
\usepackage{url}
\usepackage{amsmath,amssymb,amsfonts}
\usepackage{algorithmic}
\usepackage{graphicx}
\usepackage{textcomp}
\usepackage{xcolor}
\def\BibTeX{{\rm B\kern-.05em{\sc i\kern-.025em b}\kern-.08em
    T\kern-.1667em\lower.7ex\hbox{E}\kern-.125emX}}
\begin{document}

\title{FlourishFinder: Expert-Guided Similarity Search for Medieval Pen Flourishing\\
\thanks{We thank the Klosterneuburg Abbey research center for their collaboration in the joint project PeuAFleu. This work was funded by GFF NÖ (\#GLF21-2-005, PeuAFleu) and the FFG COIN programme (\#898085, TrustAI).
}
}

\author{
\IEEEauthorblockN{Florian Kibler}
\IEEEauthorblockA{\textit{Univ. of Applied Sciences St. Pölten} \\
St. Pölten, Austria}
\and
\IEEEauthorblockN{Jakob Huber}
\IEEEauthorblockA{\textit{Univ. of Applied Sciences St. Pölten} \\
St. Pölten, Austria}
\and
\IEEEauthorblockN{Aleksandar Miloradović}
\IEEEauthorblockA{\textit{Univ. of Applied Sciences St. Pölten} \\
St. Pölten, Austria}
\and
\IEEEauthorblockN{Tiffany Müller}
\IEEEauthorblockA{\textit{Univ. of Applied Sciences St. Pölten} \\
St. Pölten, Austria}
\and
\IEEEauthorblockN{Franz-Steven San-Diego}
\IEEEauthorblockA{\textit{Univ. of Applied Sciences St. Pölten} \\
St. Pölten, Austria}
\and
\IEEEauthorblockN{Raphael Schmidt}
\IEEEauthorblockA{\textit{Univ. of Applied Sciences St. Pölten} \\
St. Pölten, Austria}
\and
\IEEEauthorblockN{Christina Wu}
\IEEEauthorblockA{\textit{Univ. of Applied Sciences St. Pölten} \\
St. Pölten, Austria}
\and
\IEEEauthorblockN{Mohammad Chegini}
\IEEEauthorblockA{\textit{Univ. of Applied Sciences St. Pölten} \\
St. Pölten, Austria}
\and
\IEEEauthorblockN{Andreas Babic}
\IEEEauthorblockA{\textit{Univ. of Applied Sciences St. Pölten} \\
St. Pölten, Austria}
\and
\IEEEauthorblockN{Markus Seidl}
\IEEEauthorblockA{\textit{Univ. of Applied Sciences St. Pölten} \\
St. Pölten, Austria}
\and
\IEEEauthorblockN{Matthias Zeppelzauer}
\IEEEauthorblockA{\textit{Univ. of Applied Sciences St. Pölten} \\
St. Pölten, Austria}
\and
\IEEEauthorblockN{Djordje Slijepčević}
\IEEEauthorblockA{\textit{Univ. of Applied Sciences St. Pölten} \\
St. Pölten, Austria}
}

\maketitle

\begin{abstract}

The manual analysis of pen flourishing in medieval manuscripts is a time-intensive task that becomes increasingly difficult to sustain as digitization efforts expand the volume of accessible historical material.
We present \textit{FlourishFinder}, a web application that supports domain experts in similarity-based retrieval of pen flourish motifs through metric learning and human-in-the-loop feedback. The system segments manuscript page scans into patches, embeds them using a Siamese Neural Network, and retrieves visually similar motifs. Similar Feature Activation Maps provide visual explanations of retrieved matches, while expert feedback is used for periodic model fine-tuning. A preliminary usability assessment with domain experts indicates that the system is well-received, providing a practical basis for expert-guided annotation and refinement workflows. \textit{FlourishFinder} demonstrates that metric learning combined with expert feedback is a viable approach for AI-driven style analysis in digital humanities, reducing the effort required for manual visual comparison of ornamental manuscript features.
\end{abstract}


\section{Introduction}

\begin{figure}[!h]
    \centering
    \includegraphics[
        width=0.92\linewidth,
        trim=7.5cm 3.5cm 7.5cm 6.0cm,
        clip
        ]{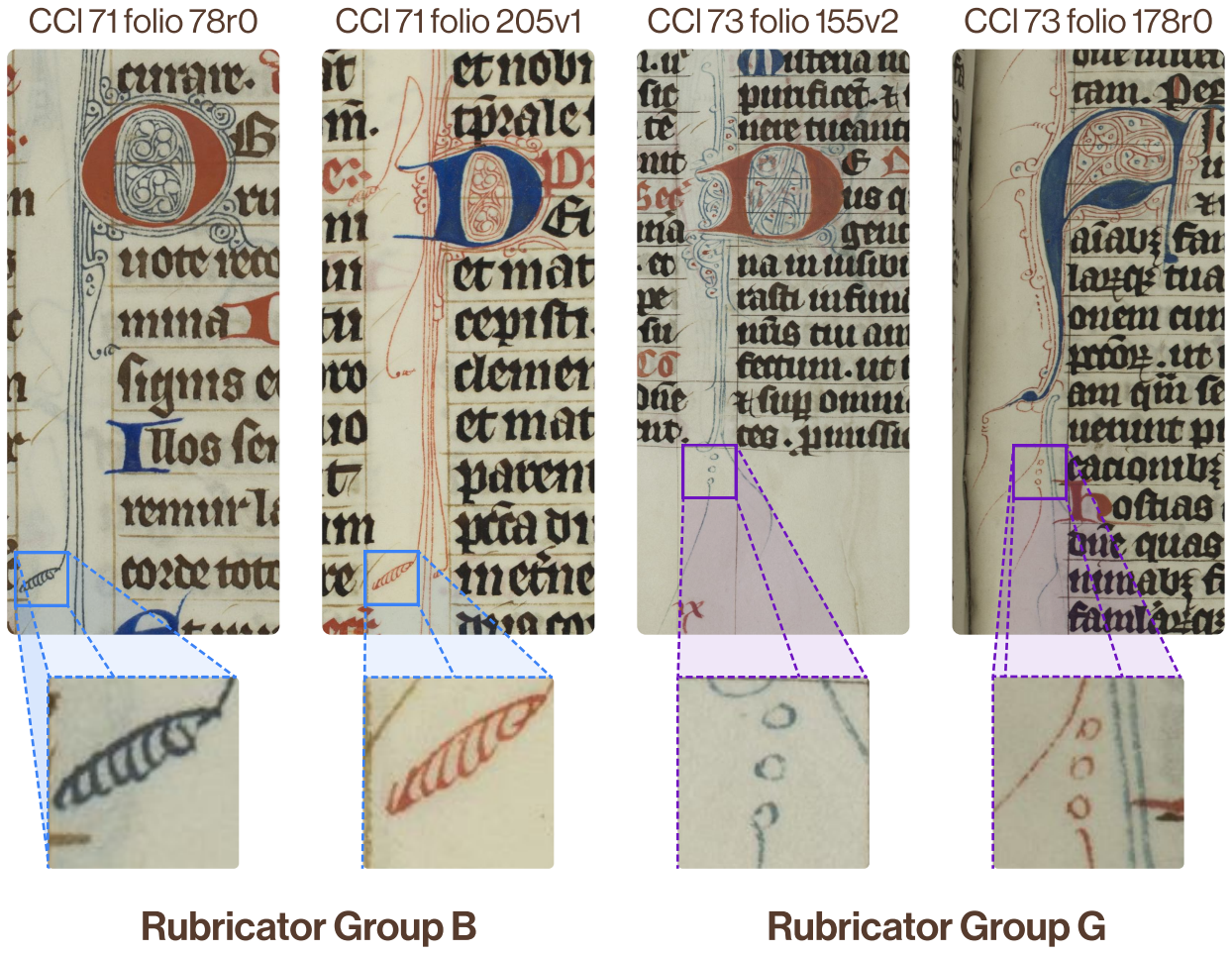}
    \caption{Pen flourishing from two different rubricator groups, shown in manuscript-page context (above) and as isolated details (below).} 
    \label{fig:flourishes}
\end{figure}

Pen flourishing is a form of decorative pen-drawn ornamentation that emerged in twelfth-century Western Europe, commonly associated with initials marking the beginning of a page or section~\cite{b1}. In medieval manuscript production, such ornament was commonly added after the main text had been copied by specialized practitioners known as rubricators. The visual characteristics that differentiate one pen flourish from another are often found in local motifs, such as loops, spirals, or palmette-like forms, and in variations in their execution (see Fig.~\ref{fig:flourishes}). Comparing these recurring patterns and decorative features across manuscripts, art historians can distinguish rubricator groups, understood as stylistic clusters that may reflect shared workshop or regional practices. Such groupings provide evidence for reconstructing manuscript production contexts and investigating wider networks of artistic exchange and trade~\cite{b1, b121}.

As digitization expands the volume of accessible historical manuscripts, the manual analysis of pen flourishing becomes increasingly difficult to scale. This creates a need for computational methods that support researchers in identifying, comparing, and classifying decorative handwriting patterns more efficiently.

To address this gap, we present \textit{FlourishFinder}, a web application that combines metric learning, interpretable similarity search, and human-in-the-loop feedback. The system is trained on 788 high-resolution pen flourishing RGB scans from two early fourteenth-century codices, \textit{CCl 71} and \textit{CCl 73}~\cite{b18,b32}. The images are automatically segmented into overlapping patches, allowing the model to capture fine-grained visual features associated with specific rubricator groups. For uploaded flourish images, \textit{FlourishFinder} retrieves visually similar patches using the learned similarity metric and highlights relevant image regions with Similar Feature Activation Maps (SFAM)~\cite{b2}. Users can further refine the model by marking retrieved patches as similar or not similar, thereby guiding the model toward a similarity representation that better reflects domain-specific criteria.

Our contribution is a domain-expert-oriented web application for similarity-based retrieval and comparative analysis of pen flourishing. Although developed for medieval manuscript analysis, its core components, including patch-based retrieval, interactive feedback, and interpretable visual exploration, are transferable to other content-based multimedia retrieval tasks.

\section{Related Work}
Research on medieval manuscript collections is characterized by two challenges, i.e., the limited availability of annotated data and the exploratory nature of expert-driven research questions. Consequently, the present work is positioned at the intersection of cultural heritage, image retrieval, visual similarity learning, and human-in-the-loop learning approaches.

Content-based retrieval in cultural heritage supports researchers in identifying recurring motifs and related artifacts across digitized collections~\cite{b24,b25}. 
These collections are difficult to annotate, as labels are often sparse and existing metadata may be uncertain~\cite{b26}. Kibler et al.~\cite{b18} proposed a deep learning-based approach for rubricator classification of pen flourishing. However, since art-historical analysis often initially aims at exploration, supervised classification with a predefined label set is only partially suitable.

Similarity learning offers an alternative by avoiding the need for a fixed class taxonomy.
To this end, Siamese Neural Networks (SNN) have been utilized for visual art analysis~\cite{b35, b36, b37}. Deep visual embeddings have been used to group artworks for discovery-oriented analysis~\cite{b16}.
Foundation models, e.g., DINO~\cite{b27,b28,b34}, provide label-free embeddings that have also been applied in this domain~\cite{b38, b39, b41}. However, general-purpose representations do not always capture fine-grained visual cues, and current approaches lack the interpretability required for expert analysis. 


These limitations motivate approaches that combine similarity retrieval, interpretability, and active learning. Class activation methods such as CAM and Grad-CAM have frequently been used to improve the transparency of Convolutional Neural Networks~\cite{b45,b46}, while more recent work has extended explainability methods to metric learning and visual retrieval~\cite{b47,b48}. SFAM is a particularly suitable approach because it identifies image regions that contribute to perceived similarity between two images without relying on class labels~\cite{b2}. Active learning selects informative examples for expert annotation~\cite{b14} and has been used to reduce annotation effort in historical document collections~\cite{b29}. Prior work on the same pen-flourishing collection relied on fixed pre-trained embeddings~\cite{b18}, leaving open how similarity results can be explained and how expert feedback can iteratively shape the embedding space.

\section{System Design and Implementation}

\subsection{Architecture} \label{sec:architecture}
\begin{figure*}[t]
  \centering
    \includegraphics[
    width=\linewidth,
    trim=1cm 3.9cm 1.8cm 0cm,
    clip
    ]{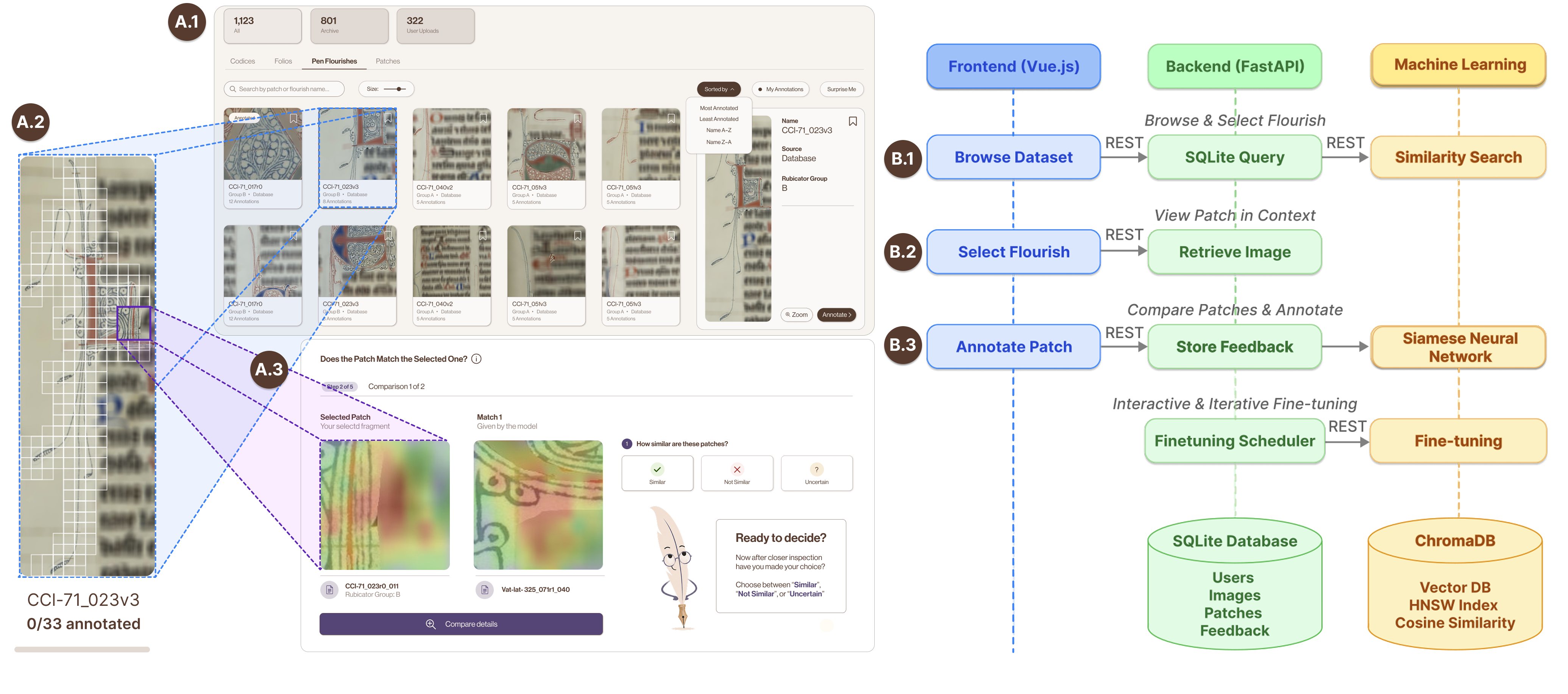}
        \caption{
        Interaction flow and system architecture of \textit{FlourishFinder}. Users (A.1) browse flourishes, (A.2) select patches, (A.3) rate retrieved matches, and inspect SFAM similarity heatmaps. On the system side, these steps are supported by (B.1) metadata retrieval, (B.2) manuscript-page and patch loading, and (B.3) user-feedback storage and periodic SNN retraining.
        }
    \label{fig:ui}
\end{figure*}

\textit{FlourishFinder} builds on a split microservice architecture (see Fig.~\ref{fig:ui}) with three main components, i.e., a frontend interface, a backend API for data management, and a dedicated machine learning service. 
Domain experts can interact with the system through the web interface, while data- and model-related tasks are handled separately in the backend. The code is available on GitHub\footnote{\url{https://github.com/fhstp/FlourishFinder}, accessed: Jun. 9, 2026.}.

\textbf{Frontend.} The frontend is implemented with Vue~3\footnote{\url{https://vuejs.org}, accessed: Jun. 9, 2026.} and Vite\footnote{\url{https://vitejs.dev}, accessed: Jun. 9, 2026.}, providing interfaces for browsing the initial pen flourish dataset, uploading manuscript page scans, retrieving similar patches, and submitting feedback on retrieval results. Styling is implemented with Tailwind~CSS~v4\footnote{\url{https://tailwindcss.com}, accessed: Jun. 9, 2026.}.

\textbf{Backend.} The backend builds on FastAPI\footnote{\url{https://fastapi.tiangolo.com}, accessed: Jun. 9, 2026.} and coordinates system operations, application logic, data and user management (including role-based access for administrators and regular users), and communication between the frontend and machine learning service through a REST API.

\textbf{Machine Learning Service.} The machine learning service is implemented with FastAPI and PyTorch 2~\cite{b42}, and handles segmentation, preprocessing, embedding generation, similarity search, and fine-tuning. Uploaded flourishes are segmented with UNet++~\cite{b3}. Non-flourishing regions are blurred with a Gaussian filter to suppress background information. The resulting crops are divided into overlapping $224 \times 224$ patches with one-third overlap, embedded, and indexed in ChromaDB\footnote{\url{https://github.com/chroma-core/chroma}, accessed: Jun. 9, 2026.} for cosine-based nearest-neighbor retrieval. User feedback is converted into triplets for periodic fine-tuning, after which embeddings and the retrieval index are updated.


\subsection{Metric Learning and Interpretability} \label{sec:metric-learning}
The core task in \textit{FlourishFinder} is visual similarity retrieval. Instead of assigning patches to fixed categories, the system learns an embedding space in which visually similar pen flourish motifs are located close to each other and visually different motifs are placed farther apart.


We employ a SNN that features a DenseNet-121 backbone~\cite{b5}, truncated at the global average pooling layer, followed by $L_2$ normalization to produce 1024-dimensional unit embeddings. Retrieval is performed in ChromaDB using cosine similarity, which is rank-equivalent to Euclidean distance for unit-normalized vectors~\cite{b30} (see Section~\ref{sec:architecture}).

The learning procedure comprises two stages: initial domain-specific fine-tuning before deployment and recurring feedback-based fine-tuning after deployment. In the initial phase, the complete feature extractor was trained with triplet loss based on Euclidean distance~\cite{b6} and a triplet-loss margin of 0.5. The 788 source images were divided using an image-level 80--20 train--test split, ensuring that all patches from a manuscript page remained within the same subset. This resulted in 630 training and 158 test images, corresponding to 57,142 training and 16,426 test patches. Training was performed for 25 epochs using Adam with a learning rate of $10^{-4}$ and a batch size of 32. Each triplet consisted of an anchor patch, a visually similar positive patch, and a dissimilar negative patch. We used random offline triplet mining, sampling anchors uniformly across rubricator groups, with one random positive from the same group and one random negative from a different group.

During feedback-based fine-tuning, triplets are generated from user annotations. If only negative feedback is available for a query patch, synthetic positives are generated by augmenting the query patch using basic image transforms, including cropping, rotation, and minor brightness jitter. A fine-tuning run is performed for one epoch using Adam with a reduced learning rate of $10^{-5}$, a batch size of 16, and the same triplet-loss margin of 0.5.

To make similarity results more transparent, \textit{FlourishFinder} generates SFAM explanations for retrieved patch pairs~\cite{b2}. SFAM identifies relevant image regions without relying on class labels, making it suitable for exploratory retrieval tasks. The resulting heatmaps highlight regions contributing to the similarity score, enabling researchers to assess whether the model focuses on relevant pen flourish structures or irrelevant background areas. \textit{FlourishFinder} allows users to provide feedback on the explanations by drawing correction masks. The collected masks are intended for future work on explanation-guided fine-tuning, extending the system beyond the similarity-based feedback mechanism.

\subsection{Backend and Data Management}
The backend uses SQLite with SQLModel to store application metadata, including users, images, extracted patches, feedback labels, and retraining logs. Each patch record references its source image and contains file paths, bounding boxes, codex metadata, and a patch UUID. ChromaDB stores the corresponding 1024-dimensional patch embeddings for similarity search via a Hierarchical Navigable Small World index with cosine similarity. The same patch UUID is used in ChromaDB metadata with retrieval-relevant patch descriptors, allowing results to be resolved back to SQL records.

User feedback is processed by a weekly scheduler that starts fine-tuning once at least 100 (empirically determined) complete triplets have been collected since the previous run. Each triplet consists of an anchor patch, a positive match, and a negative match. Alternatively, administrators may trigger fine-tuning manually. After each run, embeddings are recomputed and the retrieval index is updated. Precision (P) and Mean Average Precision (mAP) at cut-off $k=5$, alongside model weights, are logged in MLflow~\cite{b30} and displayed in the application's ``Fine-tune Run History'' table. We plan to extend the MLflow integration toward continuous model drift and system performance tracking in future work.

\subsection{User Interface}
The user interface described here corresponds to the revised version introduced after the usability evaluation in Section~\ref{sec:evaluation}. The workflow comprises four main stages.

\textbf{Data Upload.} Users upload manuscript page scans via drag-and-drop or file browser. Metadata are populated automatically when filenames follow the required convention \verb|<collection>-<manuscript>_<folio><side>| as in \verb|CCI-71_188r|; otherwise, codex and folio information can be entered manually.

\textbf{Data Browsing.} A browsing view presents the available pen flourishes with sorting and layout controls. Selecting a thumbnail opens a detail panel with metadata, an enlarged preview, zoom controls, and access to annotation.

\textbf{Data Annotation.} Users can interact with a selected pen flourish in two complementary ways. First, they can select a patch to view the five most visually similar results from the database. Second, they can contribute to model improvement by rating two system-suggested candidate patches (one similar and one dissimilar) against the corresponding patch of their selection. In both views, users assess the visual similarity between patches (\textit{Similar}, \textit{Not Similar}, or \textit{Uncertain}) and inspect the SFAM explanations that highlight the image regions that contribute to the similarity. If the highlighted regions are not relevant, users can provide corrective feedback by marking the regions on which the model should focus. First-time users are guided through their first comparison by Penny, the application's mascot (see Fig.~\ref{fig:ui}, A.3).

\textbf{Annotation Review.} The system provides users with an overview of their individual annotation process, including the number of total, processed, and pending annotations, as well as an activity chart. Previous annotations can be reopened in edit mode, enabling users to revise their similarity ratings or adjust the regions they marked as corrective feedback.

\section{Preliminary Evaluation and Usability Assessment} \label{sec:evaluation}

\begin{figure}[!h]
    \centering
    \includegraphics[width=1\linewidth]{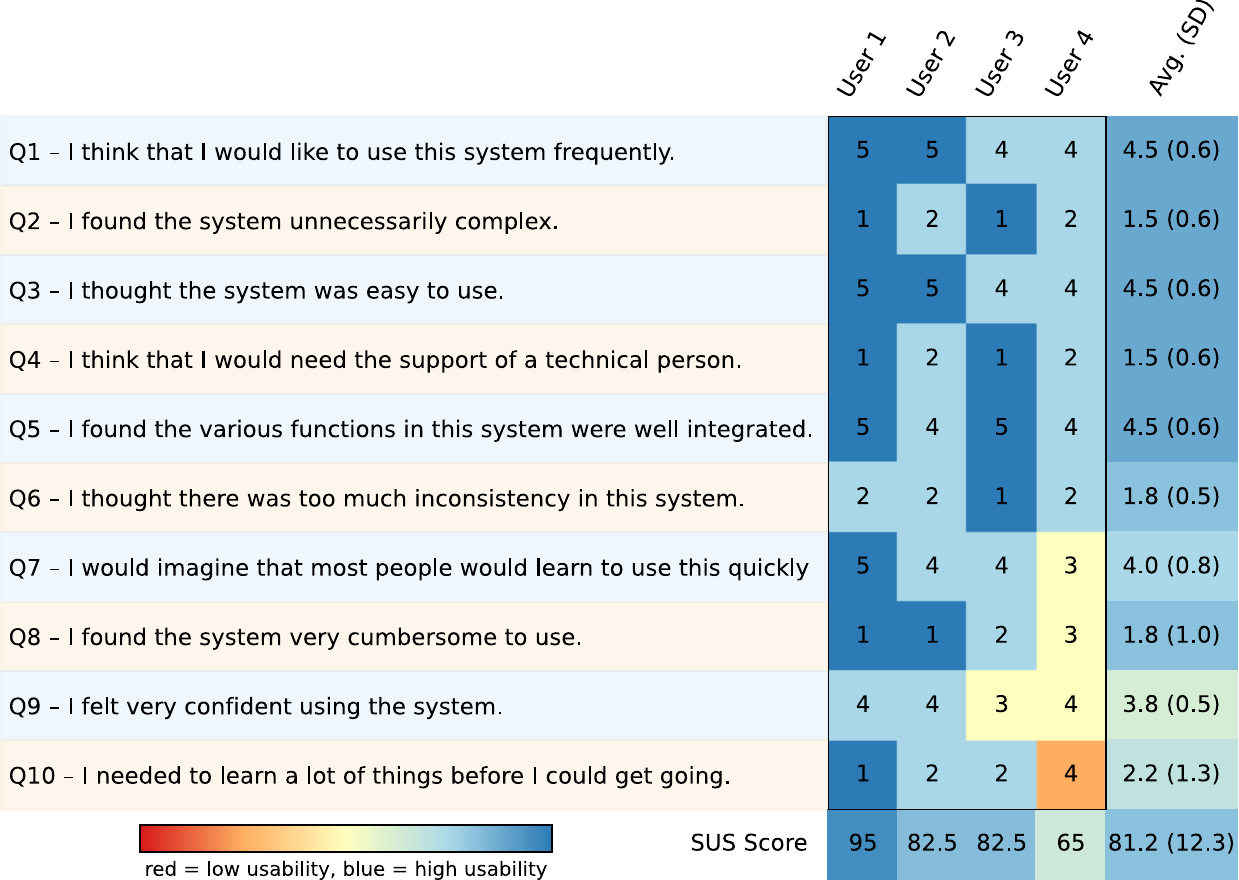}
    \caption{SUS response matrix by participant. Q1, Q3, Q5, Q7, and Q9 are positively worded (5 = strongly agree and 1 = strongly disagree). Q2, Q4, Q6, Q8, and Q10 are negatively worded (1 = strongly agree and 5 = strongly disagree). Blue indicates high usability and red indicates low usability regardless of question type. Avg. (SD) reflects raw scores per question.}
    \label{fig:usability-eval}
\end{figure}

The preliminary evaluation comprised two parts: a retrieval-performance assessment of the trained SNN and a usability assessment with domain experts. First, the initially trained SNN was evaluated on the test subset (see Section~\ref{sec:metric-learning}) to ensure that subsequent interaction-related findings were not primarily confounded by poor retrieval quality. The model achieved a P@5 of 0.987 and a mAP of 0.988, indicating reliable rubricator-level retrieval.

Usability was assessed with four domain experts using the System Usability Scale (SUS)~\cite{b33} and think-aloud observations during task-based interaction with the web application. Participants completed four tasks: uploading manuscript page scans, browsing the collection, annotating a selected pen flourish by rating two model-suggested candidate patches (one similar, one dissimilar) against a chosen patch from the flourish, and revising a previous annotation. The SUS response matrix is detailed in Fig.~\ref{fig:usability-eval}. Scores ranged from 65 to 95, with User 1 assigning the highest score (95), Users 2 and 3 each reporting 82.5, and User 4 providing the lowest score (65). Across all participants, the mean SUS score was 81.25 (SD = 12.33, 95\% CI [61.63, 100]), corresponding to an \textit{Excellent} rating (Grade A) according to~\cite{b31}. However, given the small sample size, these results should be interpreted with caution. Notably, User 4's lower score may be attributed to their computer science background, making them more attentive to inconsistencies and interaction issues.

Despite the high average score, all participants required assistance during the annotation task. Main issues included information overload and an unclear heatmap correction workflow. Users did not engage with the explanatory text or example button, suggesting guidance should be embedded directly into the task flow rather than provided as optional reference material. A subsequent targeted test of the annotation page with three domain experts evaluated two new guidance features: a step-by-step tutorial and the quill mascot guide. With these additions, participants completed the annotation task independently and responded positively.



\section{Future work and Conclusion}
\textit{FlourishFinder} opens several promising directions for future research. Expanding the dataset beyond the current two codices would increase the diversity of represented visual styles and support a broader evaluation across manuscripts and ornamental traditions. Subsequent efforts will focus on a systematic evaluation of the impact of fine-tuning, as well as additional learning strategies such as explanation-guided fine-tuning. Finally, future work should validate these findings with a larger group of domain experts.

Overall, \textit{FlourishFinder} demonstrates the feasibility of integrating metric learning, visual explanations, and expert feedback in an AI-supported style-analysis workflow. The patch-based approach for similarity search proves to be an effective way to capture fine-grained local features, reducing the time domain experts would otherwise spend on manual analysis.


\end{document}